\documentclass[letterpaper, 10 pt, conference]{ieeeconf}  

\IEEEoverridecommandlockouts                              

\usepackage{cite}
\usepackage{amsmath,amssymb,amsfonts}
\usepackage{graphicx}
\usepackage{textcomp}
\usepackage{xcolor}
\usepackage{booktabs}
\usepackage{multirow}
\usepackage{array}
\usepackage{tabularx}
\usepackage{makecell}
\usepackage{tikz}
\usetikzlibrary{arrows.meta,positioning,shapes.geometric}
\usepackage{balance}

\title{\LARGE \bf
Real-Time Underwater Object Detection: A Rigorous Benchmark of Onboard vs. Offboard Deployment for Autonomous Robots
}

 \author{Rawda Alsamahi$^{1}$, Andrea Mecchina$^{2}$, Abdalla Swikir$^{1}$, Cesare Stefanini$^{1}$, and Giulia De Masi$^{2}$
 \thanks{*This work is supported by the project "Online vs Offline Detection in the Marine Environment", SAFIR, Sorbonne University Abu Dhabi, Abu                Dhabi, UAE}
 \thanks{$^{1}$Robotics Program, Division of Computing and Mathematical Sciences,
             Mohamed bin Zayed University of Artificial Intelligence,
             Abu Dhabi, UAE 
             {\tt\small Rawda.Alsamahi@mbzuai.ac.ae}}
 \thanks{$^{2}$SAFIR, Sorbonne University Abu Dhabi, Abu Dhabi, UAE} %
 }

\begin{document}

\maketitle

\thispagestyle{empty}
\begingroup
\renewcommand\thefootnote{}
\footnotetext{This work has been submitted to the IEEE
for possible publication. Copyright may be transferred
without notice, after which this version may no longer
be accessible.}
\endgroup
\pagestyle{empty}

\begin{abstract}
Selecting where to execute visual inference is a fundamental design decision for small underwater robots, particularly within the domain of biomimetic robotics. Onboard inference supports autonomy and avoids continuous image transmission, but it is constrained by embedded computing resources and communication systems. Offboard inference can use a larger detector on a more capable computer, but its performance depends on image encoding, communication bandwidth, and link availability. This paper presents a system-level comparison of these two deployment strategies for eight-class underwater object detection, implemented on a hardware-constrained bio-inspired robotic platform. Both strategies use models from the same YOLO11 family and are evaluated on a common, consistently preprocessed dataset. In addition to conventional detection metrics, the comparison considers model size, inference latency, encoding and decoding overhead, communication demand, end-to-end response time, and operational robustness. Models trained on original, encoded--decoded, and mixed-domain data are first evaluated to determine how communication-induced image degradation affects each model scale. The best feasible candidate is then selected for each deployment strategy and assessed as part of its complete perception pipeline. The final results show that in our specific use case under hardware-constrained conditions, the onboard pipeline achieves higher detection performance and substantially lower system latency, although offboard detector processing alone might be faster. In a broader context, this study provides a practical decision framework for selecting between onboard and offboard underwater perception under different accuracy, latency, and communication constraints.

\end{abstract}

\section{INTRODUCTION}
With recent advances in robotic technologies, underwater robots have gained increasing attention for marine life monitoring, environmental inspection, diver assistance, and search-and-rescue operations \cite{petillot2019underwater}. However, deploying robotic systems underwater introduces constraints that differ significantly from those encountered by ground and aerial robots. The underwater environment imposes limitations on visibility, illumination, communication, energy availability, and hardware selection. As a result, both the physical design and the computational architecture of an underwater robot must be chosen carefully to ensure reliable operation in real-world conditions\cite{petillot2019underwater}.

\begin{figure}
    \centering
    \includegraphics[width=1\linewidth]{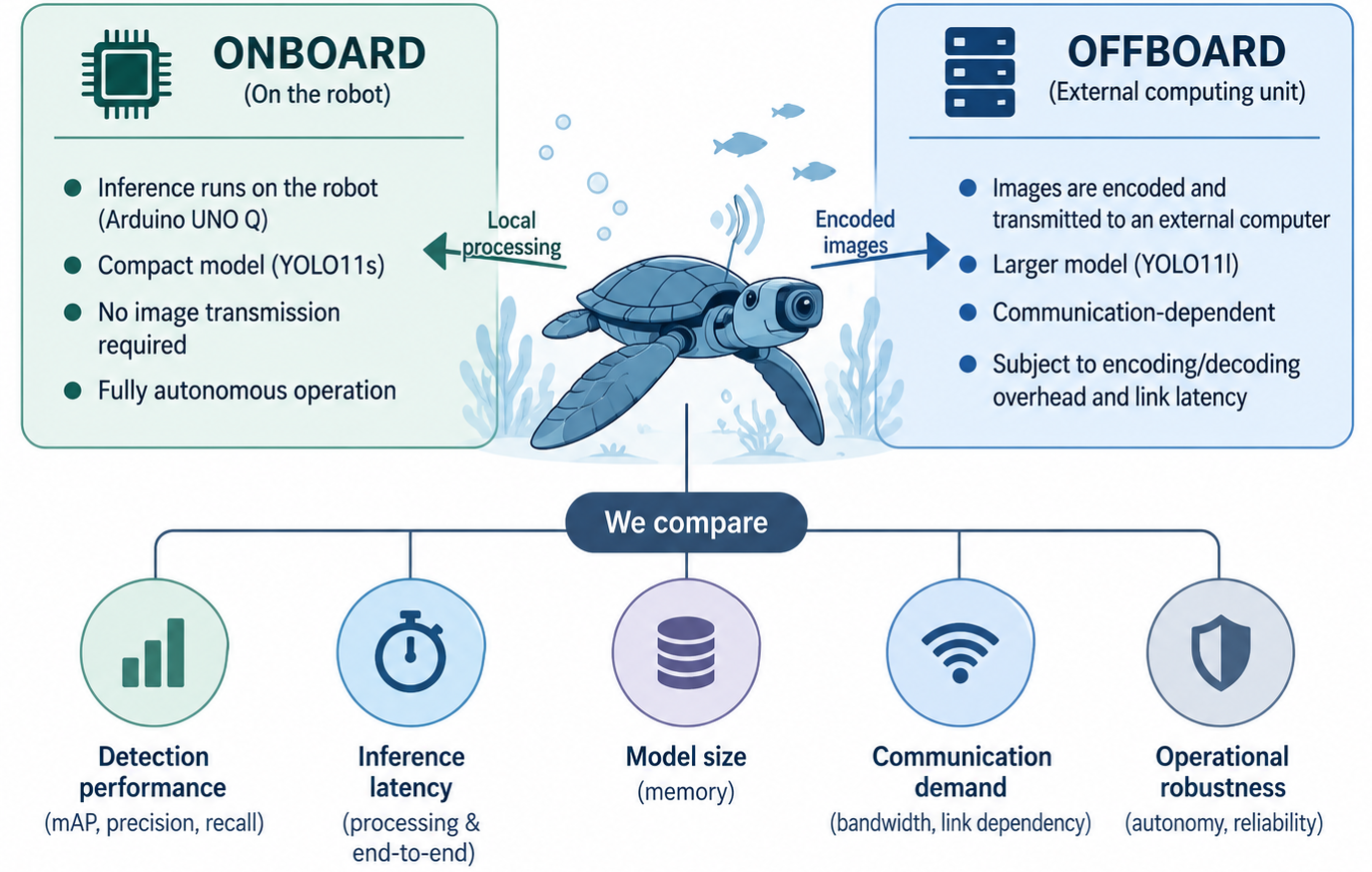}
    \caption{Overview of the system-level onboard--offboard comparison. The same underwater sensing task is evaluated using local embedded inference and communication-dependent remote inference.}
    \label{fig:paper_overview}
\end{figure}

For small bio-inspired platforms, camera-based perception is particularly attractive because it avoids the need for bulky sensing hardware while providing semantically rich information about the surrounding environment\cite{infanti2026}. However, object detection in underwater environments remains challenging, as image quality is affected by light absorption, color distortion, suspended particles, non-uniform illumination, and low contrast\cite{akkaynak2018revised,akkaynak2019seathru}.

In addition to these visual-domain challenges, underwater robotic perception is constrained by the platform's computational resources\cite{luvisutto2022robotic}. Small robotic systems typically have limited memory, processing power, and energy budget, which directly affects the choice of model architecture and deployment strategy. A detector that performs well on a desktop machine may therefore be unsuitable for real-time deployment on a constrained robotic platform.

These constraints motivate the need for domain-specific perception pipelines that balance detection performance with latency, memory usage, power consumption, and communication requirements. In particular, for a bio-inspired robotic platform, the placement of visual inference becomes a critical system-level design choice. Inference may be performed entirely onboard using edge-optimized models or offloaded to an external computing unit capable of running larger models. Each strategy presents a different trade-off between accuracy, computational cost, and communication dependency.

In this work, we compare two deployment strategies for underwater object detection: \textbf{onboard edge detection} and \textbf{offboard detection}, as
summarized in Figure~\ref{fig:paper_overview}. Onboard edge detection performs all inference onboard using edge-optimized models, enabling fully autonomous operation without external dependencies. Offboard detection, on the other hand, captures images from the robot, compresses them, and transmits them to a central computing unit, where larger and potentially more accurate models process the data. However, communication — particularly the limited bandwidth and high propagation delay of long-range acoustic links versus shorter-range optical alternatives — represents a major constraint for offboard underwater perception
\cite{akyildiz2005underwater,kaushal2016underwater}.

The research question is therefore: \emph{under which operating conditions does onboard or offboard inference provide the more suitable underwater perception strategy?} The comparison is intentionally system-level. Different model capacities are used because the two deployment locations impose different hardware constraints; fairness is obtained by applying the same dataset, object taxonomy, field of view, evaluation metrics, and model family, while explicitly reporting the resource and communication costs associated with each strategy.

The main contributions of this work are:
\begin{itemize}
    \item a unified experimental framework for comparing onboard and offboard underwater object-detection pipelines;
    \item a system-level comparison based on detection performance, model size, local inference latency, communication overhead, end-to-end response time, autonomy, and deployment complexity, applied to a specific use case; 
    \item practical deployment guidance that identifies the conditions under which each strategy is preferable.
\end{itemize}



\section{Related Work}

\subsection{Underwater Visual Perception}
Underwater robots increasingly rely on cameras for object recognition, navigation, inspection, and interaction because visual sensing provides rich semantic information with relatively compact hardware \cite{mcconnell2022perception}. However, underwater image formation is strongly affected by wavelength-dependent absorption and scattering, which introduce color attenuation, low contrast, haze, and loss of detail. The severity of these effects varies with depth, turbidity, illumination, and camera-to-object distance, producing substantial appearance variation across operating conditions \cite{uplavikar2019underwater}. These degradations affect not only image quality but also robotic perception tasks such as detection, tracking, and visual localization.

Underwater-robotics studies have addressed these limitations through image restoration and enhancement. For example, learning-based methods have been developed for real-time color correction and improved visual perception on underwater robots \cite{li2018watergan,islam2020fast}. Nevertheless, enhancement or compression can modify the image distribution received by a detector, and improved perceptual quality does not necessarily imply improved task performance. Detector robustness should therefore be evaluated using the images actually produced by the deployed sensing and processing pipeline.

\subsection{Onboard Perception and Computational Offloading}
Executing perception onboard enables an underwater robot to generate detections without continuous access to an external computer. This supports greater autonomy and avoids communication delays, but restricts the detector according to the robot's available computation, memory, and energy. Consequently, embedded underwater detection research commonly employs compact YOLO variants, model compression, or hardware-specific optimization. For example, YOLO-UOD adapts YOLOv4-tiny for embedded underwater detection and demonstrates real-time execution on a Jetson Nano \cite{zhao2022yolouod}. Related work has integrated visual detection and tracking into underwater robotic systems for tasks such as biological monitoring and intervention \cite{dayoub2015starfish} and multi-robot convoying\cite{shkurti2017convoying}. These studies demonstrate the value of local perception while emphasizing that model accuracy cannot be considered independently of embedded deployability.

Cloud and edge robotics provide an alternative in which sensor data or intermediate representations are transmitted to a more capable computer. Such architectures allow robots to employ larger perception models or share centralized resources \cite{kehoe2015cloud,mohanarajah2015rapyuta}. Related work on collaborative edge–cloud inference has also shown that the placement of neural-network computation involves trade-offs between local computation, communication overhead, latency, and energy consumption\cite{kang2017neurosurgeon}. However, offloading introduces communication-dependent latency and possible data loss. Chinchali et al.\ showed through robotic vision experiments that offloading decisions must balance the accuracy of stronger remote models against network delay and congestion \cite{chinchali2021offloading}. End-to-end response time must therefore include acquisition, encoding, transmission, decoding, inference, and post-processing rather than remote inference alone.

This trade-off is especially significant underwater. Acoustic communication provides long range but generally limited bandwidth and high propagation delay, while optical and radio links are restricted by range, alignment, attenuation, or operating conditions \cite{akyildiz2005underwater}. Transmitting camera imagery may consequently require lossy compression or a short-range high-bandwidth link. Compression reduces bandwidth demand but can remove small-object details and introduce artifacts, directly affecting the input distribution of the remote detector.

\subsection{Positioning of This Work}
Prior research has studied underwater visual perception, embedded detection, and robotic computational offloading, but these topics are commonly evaluated separately. Underwater-detection work primarily optimizes model accuracy or computational efficiency, whereas cloud-robotics work typically assumes terrestrial communication conditions. Comparatively little attention has been given to how deployment location, model capacity, communication overhead, and transmission-induced image degradation interact in an underwater robotic perception system.

This work addresses that gap through a controlled comparison of two practical deployment strategies: onboard inference using a compact detector on an embedded robotic platform, and offboard inference using a larger detector on an external computer. The strategies are compared using detection performance, class-wise behavior, model size, processing latency, communication dependence, and robustness to encoded--decoded imagery. The objective is not to propose another detector architecture, but to characterize the system-level trade-offs that guide perception deployment on resource-constrained underwater robots.


\section{Deployment Strategies}
\label{sec:strategies}

\subsection{System Context}
The target system is a small bio-inspired underwater robot equipped with a camera and an Arduino UNO Q (a Qualcomm QRB2210-based edge AI board with 4 GB RAM). The perception task is to detect eight classes: \textit{unknown}, \textit{scallop}, \textit{starfish}, \textit{fish}, \textit{corals}, \textit{diver}, \textit{turtle}, and \textit{jellyfish}. For an input image $I$, the detector produces
\begin{equation}
\mathcal{D}(I)=\{(b_i,c_i,s_i)\}_{i=1}^{N},
\end{equation}
where $b_i$, $c_i$, and $s_i$ are the bounding box, class label, and confidence score of detection $i$.

The deployment decision is treated as a multi-objective problem. Let $A$ denote detection performance, $T$ end-to-end latency, $C$ communication demand, $M$ memory and storage demand, and $R$ operational robustness. A strategy is suitable only if it satisfies the mission constraints on these quantities; maximizing accuracy alone is insufficient.

\subsection{Onboard Pipeline}
\begin{figure}
    \centering
    \includegraphics[width=1\linewidth]{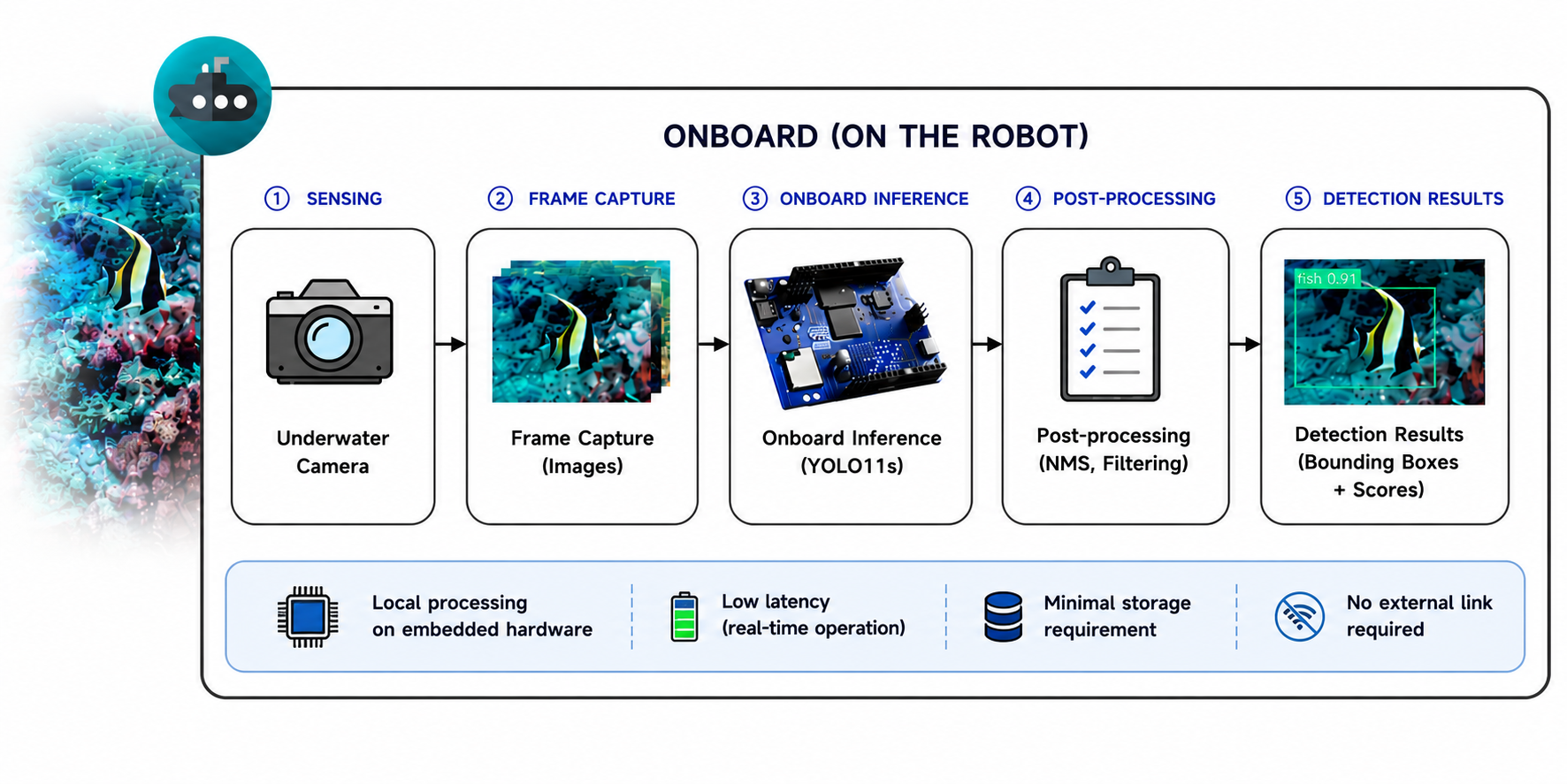}
    \caption{Onboard inference pipeline. Image data remain on the robot; only detections or compact metadata need to leave the platform.}
    \label{fig:onboard_pipeline}
\end{figure}

Figure~\ref{fig:onboard_pipeline} shows the onboard pipeline. The camera frame is acquired and preprocessed locally, after which a compact YOLO11 detector runs on the MPU (Linux subsystem) of the Arduino UNO Q. Postprocessing converts raw model outputs into bounding boxes, labels, and confidence scores. Only the resulting detections or other compact metadata need to be stored or transmitted.

The onboard end-to-end latency is
\begin{equation}
T_{\mathrm{on}}=T_{\mathrm{capture}}+T_{\mathrm{infer,on}}+T_{\mathrm{post}}.
\end{equation}
Its principal advantages are autonomy, deterministic local processing, and negligible per-frame communication demand. Its limitations are the memory, compute, and thermal constraints of the embedded platform.

\subsection{Offboard Pipeline}
\begin{figure}
    \centering
    \includegraphics[width=\linewidth]{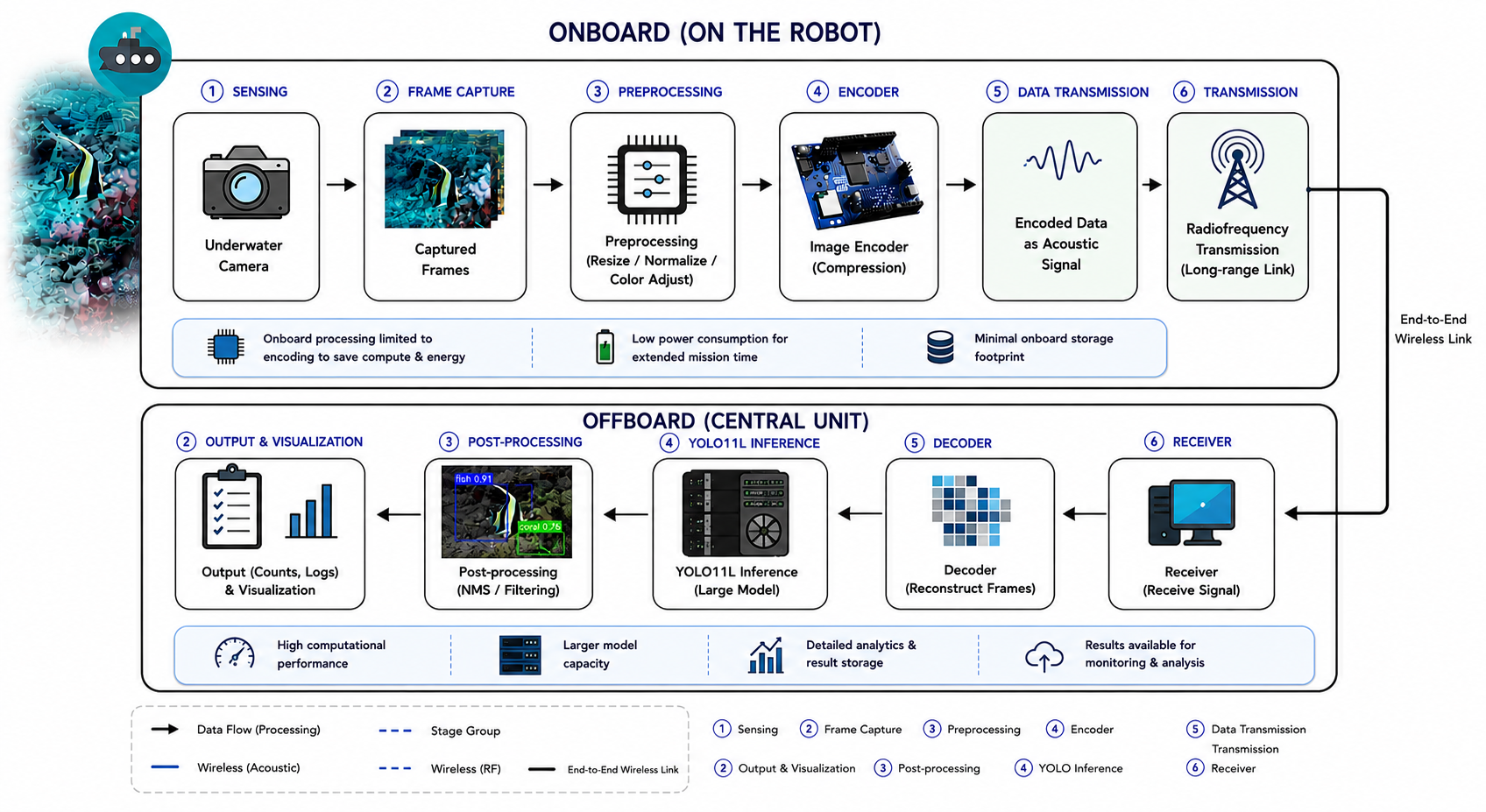}
    \caption{Offboard inference pipeline. Image encoding and transmission enable inference on a more capable computer but add communication dependency and latency.}
    \label{fig:offboard_pipeline}
\end{figure}

Figure~\ref{fig:offboard_pipeline} shows the offboard pipeline. The robot captures and encodes each frame before transmission. The central computing unit receives and decodes the payload, executes a larger YOLO11 detector, and post-processes the predictions. The result may be returned to the robot or stored centrally.

The offboard end-to-end latency is
\begin{equation}
\begin{split}
T_{\mathrm{off}}={}&T_{\mathrm{capture}}+T_{\mathrm{encode}}+T_{\mathrm{transm}}\\
&+T_{\mathrm{decode}}+T_{\mathrm{infer,off}}+T_{\mathrm{post}}.
\end{split}
\end{equation}
For an encoded payload of $S$ bytes and an effective throughput of $B$ bit/s,
\begin{equation}
T_{\mathrm{transm}} \approx \frac{8S}{B}+T_{\mathrm{protocol}},
\end{equation}
where $T_{\mathrm{protocol}}$ captures packetization, retransmission, and other link overheads. A faster offboard model does not necessarily provide a faster response if transmission dominates the pipeline.

\subsection{Strategy Characteristics}
Table~\ref{tab:strategy_characteristics} presents a summary of the different deployment strategies’ characteristics. The entries describe the expected system behavior; measured quantities are reported later.

\begin{table*}[t]
\centering
\caption{Characteristics of the onboard and offboard deployment strategies.}
\label{tab:strategy_characteristics}

\scriptsize
\setlength{\tabcolsep}{3.5pt}
\renewcommand{\arraystretch}{1.08}

\begin{tabularx}{\textwidth}{
    >{\raggedright\arraybackslash\bfseries}p{2.25cm}
    >{\raggedright\arraybackslash}X
    >{\raggedright\arraybackslash}X
}
\toprule
Criterion & \textbf{Onboard inference} & \textbf{Offboard inference} \\
\midrule

Inference location
& Arduino UNO Q carried by the robot
& External central computing unit \\

Model capacity
& Limited by embedded memory and computation
& Less constrained; limited by the selected central computing hardware \\

Image transmission
& Not required
& Required for every processed frame or selected frames \\

Latency composition
& Capture, preprocessing, local inference, and postprocessing
& Capture, encoding, transmission, decoding, inference, and postprocessing \\

Communication dependence
& Low; detections can be produced without an active communication link
& High; link interruption prevents remote inference \\

Bandwidth demand
& Low; only when detection metadata are transmitted
& High and proportional to the encoded frame size and processing rate \\

Image fidelity
& The direct camera-domain image is available to the detector
& Reduced by compression, resizing, and grayscale conversion \\

Autonomy and fault tolerance
& High; perception remains available during communication loss
& Lower; operation depends on the central unit and communication \\

Scalability
& Computation scales with the number of robots because each robot processes data locally
& Central computation and network load increase with the number and frame rate of robots \\

Energy distribution
& More computation energy is consumed onboard, but less communication energy is required
& Less inference computation occurs onboard, but communication and central-compute energy increase \\

Data exposure
& Raw images can remain onboard
& Compressed visual data leave the robot \\

Maintenance 
& The model must be deployed separately to each robot
& The model can be updated centrally \\

Primary advantage
& Autonomous perception with a bounded local processing path
& Access to higher-capacity models and centralized processing \\

Primary limitation
& Restricted model capacity and embedded inference latency
& Communication latency, bandwidth demand, and link dependence \\

\bottomrule
\end{tabularx}
\end{table*}


\section{Methodology}
\label{sec:methodology}

\subsection{Dataset Preparation}
The dataset is derived from RUOD and was adapted to the target robotic scenario. The \textit{echinus} class was removed, while \textit{holothurian} and \textit{cuttlefish} were merged into \textit{unknown}. Images smaller than $1280\times960$ were removed. The remaining images were center-cropped to $1280\times960$, and YOLO bounding-box annotations were transformed accordingly. Objects removed by the crop were excluded. This common preprocessing ensures that both strategies are evaluated with the same field of view and annotation set.

The final dataset contains 2,977 images: 2,090 training, 293 validation, and 594 test images. Table~\ref{tab:dataset_distribution} reports the corresponding object-instance counts.

\begin{table}[h]
\centering
\caption{Object-instance distribution after preprocessing.}
\label{tab:dataset_distribution}
\small
\begin{tabular}{lrrrr}
\toprule
\textbf{Class} & \textbf{Train} & \textbf{Val.} & \textbf{Test} & \textbf{Total} \\
\midrule
Unknown   & 1097 & 167 & 338 & 1602 \\
Scallop   & 919  & 152 & 265 & 1336 \\
Starfish  & 767  & 110 & 255 & 1132 \\
Fish      & 1019 & 159 & 340 & 1518 \\
Corals    & 942  & 153 & 205 & 1300 \\
Diver     & 791  & 137 & 180 & 1108 \\
Turtle    & 92   & 13  & 25  & 130  \\
Jellyfish & 290  & 23  & 118 & 431  \\
\midrule
Total & 5917 & 914 & 1726 & 8557 \\
\bottomrule
\end{tabular}
\end{table}

\subsection{Communication-Domain Dataset}
\begin{figure}[t]
\centering
\includegraphics[width=\linewidth]{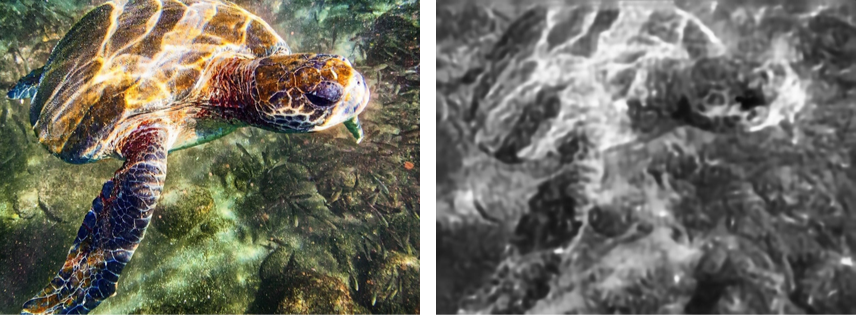}
\caption{Representative original and encoded--decoded images.}
\label{fig:domain_examples}
\end{figure}

To reproduce the image distribution observed by the offboard detector, each image was passed through the same encoder--decoder process used by the communication pipeline. Split membership and annotations were preserved. The resulting images contain the compression, color, and reconstruction effects introduced before remote inference. A mixed training set containing both original and encoded--decoded images was also created to test whether exposure to both domains improves robustness. Representative examples of the original and encoded–decoded image domains are shown in Figure \ref{fig:domain_examples}.

Among multiple trained deep residual convolutional encoder--decoder models, a model with an input resolution of $1280 \times 960$ was selected. The model selection was performed by comparing the reconstruction performance of the candidate models in terms of structural similarity index measure (SSIM), considering the mean, median, standard deviation, and the best- and worst-performing cases.

The dataset consists of 2977 RGB JPEG images. Before encoding, each image was converted to 8-bit grayscale and normalized to $[0,1]$. The encoder maps each $1280 \times 960$ input image to a binary latent representation of size $30 \times 40 \times 16$, where each element is represented by one bit. The resulting representation therefore contains $19200$ bits, corresponding to exactly $2400$ bytes per image. This size is fixed by the architecture and does not include any additional communication-protocol overhead. Compared with the $1\,228\,800$ bytes required by an uncompressed 8-bit grayscale image, the encoded representation corresponds to $0.015625$ bits per pixel and a compression ratio of $512{:}1$.

The decoder reconstructs a $1280 \times 960$ 8-bit grayscale image from the binary representation. The reconstructed images were stored as JPEG files and subsequently used for detector training and evaluation.

\subsection{Model Candidates and Selection Logic}
All candidates are from the YOLO11 family and use a $640\times640$ detector input. YOLO11 was chosen because it provides a practical balance between detection performance and deployment flexibility, and because it can be exported to formats suitable for embedded inference on the Arduino UNO Q. Using the same detector family across all strategies allows the comparison to focus more directly on the effect of model scale, deployment location, and communication constraints, as all variants share the same topology with the exact same macro-architecture. YOLO11s represents the onboard-feasible model scale, which was selected as the deployable small model, whereas YOLO11l represents the larger offboard model scale. 

Preliminary experiments indicated that YOLO11l outperformed YOLO11x under the considered setup.
To determine whether a larger detector would provide a meaningful advantage for the offboard configuration, we compared the decoded-trained YOLO11l model with an additional decoded-trained YOLO11x model. Although YOLO11x has higher model capacity, it did not improve detection performance on either test domain. On the decoded test set, YOLO11l achieved higher precision, recall, F1-score, mAP50, and mAP50--95 than YOLO11x, with mAP50--95 decreasing from 0.3570 for YOLO11l to 0.3389 for YOLO11x. The difference was more pronounced when evaluating cross-domain generalization on the normal test set, where YOLO11l achieved an mAP50--95 of 0.1298 compared with only 0.0511 for YOLO11x. These results suggest that increasing the detector size from YOLO11l to YOLO11x did not provide a performance benefit under the available training data and may have reduced generalization. Therefore, YOLO11l was selected as the large/offboard model because it provided a better trade-off between detection accuracy, model capacity, and expected computational cost.

For each scale, three models were trained using original, encoded--decoded, and mixed-domain data. Every model was evaluated on both original and encoded--decoded test sets. These six runs 
are controlled supporting experiments used to: (1) quantify sensitivity to communication-induced domain shift, and (2) select one candidate for the onboard pipeline and one for the offboard pipeline.

The supporting model-selection experiments are summarized in Table~\ref{tab:model_selection_matrix}, where small and large model variants trained on original, encoded--decoded, and mixed-domain data are evaluated on both test domains to assess candidate performance and cross-domain robustness.










\begin{table*}[t]
\centering
\caption{Model configurations used for candidate selection and cross-domain robustness evaluation. 
}
\label{tab:model_selection_matrix}
\small
\begin{tabularx}{\textwidth}{p{1.6cm}p{2.2cm}p{1.5cm}p{2.4cm}p{2.3cm}X}
\toprule
\textbf{Deployment} &
\textbf{Model ID} &
\textbf{Architecture} &
\textbf{Training data} &
\textbf{Evaluation data} &
\textbf{Experimental purpose} \\
\midrule

Onboard /\newline Offboard
& Small-Normal /\newline Large-Normal
& YOLO11s /\newline YOLO11l
& Original
& Original; encoded--decoded
& Baseline onboard /\newline offboard candidate trained on unaltered imagery \\

\midrule

Onboard /\newline Offboard
& Small-Decoded /\newline Large-Decoded
& YOLO11s /\newline YOLO11l
& Encoded--decoded
& Original; encoded--decoded
& Evaluates robustness gained from training on transmission-degraded imagery \\

\midrule

Onboard /\newline Offboard
& Small-Mixed /\newline Large-Mixed
& YOLO11s /\newline YOLO11l
& Mixed
& Original; encoded--decoded
& Evaluates if mixed-domain training improves cross-domain generalization \\

\bottomrule
\end{tabularx}
\end{table*}
The onboard candidate is selected subject to successful deployment on the Arduino UNO Q, then ranked by performance on the camera-domain test set. The offboard candidate is selected primarily by performance on the encoded--decoded test set because this is the domain encountered after transmission. Mixed-domain performance is used to determine whether one model can remain robust to both direct and reconstructed imagery.

\subsection{Evaluation Metrics}
Detection performance is evaluated using precision, recall, mAP@0.5, and mAP@0.5:0.95, including class-wise values. Precision measures the fraction of predicted detections that are correct, while recall measures the fraction of annotated objects that are detected. Class-wise reporting is necessary because turtle and jellyfish contain substantially fewer instances than the other classes.

The system-level metrics are:
\begin{itemize}
    \item model file size and deployability on the target platform;
    \item local inference latency for the onboard model;
    \item encoding and decoding latency for the offboard model;
    \item encoded payload size and  transmission latency;
    \item end-to-end latency and effective processing rate;
    \item memory usage; 
   \item qualitative autonomy, scalability, communication dependency, and failure behavior.
\end{itemize}

\subsection{Measurement Protocol}
All detection results are produced from the held-out test split using identical confidence and intersection-over-union (IoU) settings. 

Onboard inference latency was measured directly on the Arduino UNO Q using 200 images sampled from the test set. Each image had a resolution of (1280 x 960) pixels and was processed using a confidence threshold of 0.5. Five preliminary inference runs were performed as warm-up iterations and excluded from the reported measurements. One timed inference was then recorded for each test image, resulting in 200 measured runs. The benchmark timed the complete \texttt{object\_detection.detect()} operation, including preprocessing, inference, and postprocessing.”. All 200 runs completed successfully, with no inference failures. We report the mean, median, standard deviation, minimum, maximum, and percentile latency values to characterize both typical performance and worst-case behavior.

For the offboard strategy, processing latency was measured on the central computing unit using the selected large detector and CPU inference. The same set of 200 test images was processed, and all runs completed successfully. Two timing measurements were recorded: the duration of the complete \texttt{model.predict()} call and the internal timing values reported by Ultralytics for preprocessing, inference, and post-processing. The complete prediction call was used as the primary offboard processing-latency measurement because it captures the detector invocation more comprehensively than the inference-only value. Image encoding, communication, reception, and decoding were measured separately and were not included in this processing benchmark.



\section{Results}
\label{sec:results}

\subsection{Supporting Model-Selection Results}

Table~\ref{tab:cross_domain_results} reports the performance of the six candidate models on both test domains. The results are used to examine three questions: how much performance is lost when a model trained on original images receives encoded--decoded inputs; whether domain-specific training recovers that loss; and whether mixed-domain training provides useful robustness without substantially reducing performance on the original test set.

\begin{table*}[t]
\centering
\caption{Cross-domain detection results used for deployment-candidate selection.}
\label{tab:cross_domain_results}
\small
\setlength{\tabcolsep}{4.5pt}
\begin{tabular}{lllrrrrrrrr}
\toprule
& & &
\multicolumn{4}{c}{\textbf{Original test set}} &
\multicolumn{4}{c}{\textbf{Encoded--decoded test set}} \\
\cmidrule(lr){4-7}
\cmidrule(lr){8-11}
\textbf{Scale} &
\textbf{Model} &
\textbf{Training data} &
\textbf{P} &
\textbf{R} &
\textbf{mAP50} &
\textbf{mAP50--95} &
\textbf{P} &
\textbf{R} &
\textbf{mAP50} &
\textbf{mAP50--95} \\
\midrule
Small &
Small-Normal &
Original &
\textbf{0.8363} & \textbf{0.7218} & \textbf{0.8058} & \textbf{0.6021} &
0.4894 & 0.2149 & 0.2240 & 0.1276 \\

Small &
Small-Decoded &
Encoded--decoded &
0.2780 & 0.1017 & 0.0831 & 0.0460 &
0.6805 & 0.5562 & 0.5844 & 0.3809 \\

Small &
Small-Mixed &
Mixed &
0.8230 & 0.7075 & 0.7854 & 0.5709 &
0.4564 & 0.3059 & 0.3098 & 0.1836 \\
\midrule
Large &
Large-Normal &
Original &
0.8273 & 0.7360 & 0.8246 & 0.6012 &
0.3086 & 0.1590 & 0.1296 & 0.0700 \\

Large &
Large-Decoded &
Encoded--decoded &
0.3454 & 0.2670 & 0.2180 & 0.1298 &
0.7032 & 0.5118 & 0.5654 & 0.3570 \\

Large &
Large-Mixed &
Mixed &
0.8348 & 0.7106 & 0.7750 & 0.5603 &
\textbf{0.7579} & \textbf{0.5385} & \textbf{0.6007} & \textbf{0.4070} \\
\bottomrule
\end{tabular}
\end{table*}

As shown in Table~\ref{tab:cross_domain_results}, models trained only on the original domain experience a substantial reduction in detection performance when evaluated on encoded--decoded images. Training directly on encoded--decoded data improves performance in that domain but considerably reduces accuracy on original images. In contrast, mixed-domain training provides the strongest balance across both test conditions, retaining relatively high performance on original images while achieving high encoded--decoded mAP50.


Model selection was performed separately for each deployment configuration. YOLO11s was considered for onboard deployment due to the computational constraints of the Arduino UNO Q, whereas YOLO11l was considered for offboard deployment on the more capable central unit. Within each scale, the three training variants were then compared on the test domain corresponding to their intended operation (Table \ref{tab:cross_domain_results}). For onboard inference, Small-Normal achieved the best performance on the original test set and was therefore selected. For offboard inference, Large-Mixed achieved the best performance on the encoded–decoded test set and was selected as the offboard model.

\subsection{Latency Comparison}
Table~\ref{tab:processing_latency} reports the inference latency of both the onboard and offboard models. The onboard model achieved a median object-detection latency of 2.31 s per image, with a mean latency of 2.28 ± 0.36 s and a 95th-percentile latency of 2.79 s, measured over 200 test images after five warm-up runs, corresponding to an approximate inference throughput of 0.44 FPS.

On the central device, the offboard model achieved a median processing latency of 710.93 ms per image, with a mean latency of 752.47 ± 109.80 ms and a 95th-percentile latency of 993.88 ms over 200 encoded–decoded test images, corresponding to an approximate throughput of 1.33 FPS. Thus, when communication-related operations are excluded, the offboard configuration processes an image in approximately one third of the time required by the onboard configuration. Both configurations completed all 200 runs.

\begin{table}[h!]
\centering
\caption{Processing-latency comparison between the onboard and offboard object-detection configurations over 200 images.
}
\label{tab:processing_latency}
\small
\begin{tabular}{lrr}
\toprule
\textbf{Metric} & \textbf{Onboard} & \textbf{Offboard} \\
\midrule
Mean latency (ms)       & 2277.35 & 752.47 \\
Median latency (ms)     & 2312.30 & 710.93 \\
Standard deviation (ms) & 361.60  & 109.80 \\
Minimum latency (ms)    & 1477.64 & 630.46 \\
Maximum latency (ms)    & 3109.77 & 1301.33 \\
P90 latency (ms)        & 2668.16 & 923.06 \\
P95 latency (ms)        & 2794.31 & 993.88 \\
P99 latency (ms)        & 3032.29 & 1074.82 \\
Throughput (FPS)        & 0.439   & 1.329 \\
Successful runs         & 200/200 & 200/200 \\
\bottomrule
\end{tabular}
\end{table}

\subsection{Primary Onboard--Offboard Comparison}

Table~\ref{tab:primary_comparison} reports the overall metric performance of the two selected deployment candidates under their corresponding operating conditions. The onboard candidate is the small model trained and evaluated on original images, while the offboard candidate is the large mixed-domain-trained model evaluated on encoded--decoded images. Therefore, the comparison reflects the end-to-end deployment setting rather than an isolated model-capacity comparison.

Overall, the onboard candidate achieves higher detection accuracy on original images, with an mAP50 of 0.8058 and an mAP50--95 of 0.6021. The offboard candidate, evaluated after the encoded--decoded image transformation, achieves an mAP50 of 0.6007 and an mAP50--95 of 0.4070. This reduction is expected because the offboard pipeline operates on images that have undergone encoding and decoding, which can reduce fine texture, alter color information, and weaken object boundaries. However, the offboard candidate still maintains reasonable detection performance under degraded-image conditions, suggesting that mixed-domain training improves robustness to the visual artifacts introduced by image transmission.

Although offboard detector processing is faster (\(0.752\) s versus \(2.277\) s per image; Table~\ref{tab:processing_latency}), these values exclude encoding, communication, and decoding. Because the dataset-generation did not record component-level timings, the end-to-end estimate combines an existing Raspberry Pi encoder-and-packing benchmark (\(0.368\pm0.006\) s
; \(n=9\) after excluding the first warm-up run
), used as a proxy for the Arduino UNO Q encoder, and a new unpacking-and-decoding benchmark of the same autoencoder performed on an Apple M4 Pro CPU (\(0.174\pm0.008\) s; \(n=200\) after five warm-up runs); see Table~\ref{tab:primary_comparison}. The modem considered for this project is instead the Succorfish Delphis Underwater Acoustic Modem~\cite{succorfishDelphis}. In this case, the fixed 2400-byte payload requires 38 modem packets and at least \((2400\times8)/463=41.469\) s at the modem maximum throughput. Combining these terms gives \(T_{\mathrm{off}}\geq0.368+41.469+0.174+0.752=42.763\) s, which is \(40.486\) s greater, or \(18.78\) times the onboard latency. This is a lower-bound estimate excluding additional protocol delays, acoustic propagation, and retransmissions.


Let $S$ be the encoded frame size and let
\begin{equation}
T_{\mathrm{off}}=T_{\mathrm{capt}}+T_{\mathrm{encode}}+T_{\mathrm{transm}}+T_{\mathrm{decode}}+T_{\mathrm{infer,off}}+T_{\mathrm{post}}.
\end{equation}
For the break-even analysis, common capture and postprocessing terms are assumed to cancel; hence, \(T_{\mathrm{fixed,off}} =0.368+0.174+0.752=1.294\) s.
Ignoring protocol overhead, the throughput threshold at which both strategies have equal latency is
\begin{equation}
B^{*}=\frac{8S}{T_{\mathrm{on}}-T_{\mathrm{fixed,off}}},
\end{equation}
provided $T_{\mathrm{on}}>T_{\mathrm{fixed,off}}$. Offboard inference is faster only when the effective link throughput exceeds $B^{*}$. If $T_{\mathrm{on}}\leq T_{\mathrm{fixed,off}}$, the offboard strategy cannot be faster even with negligible transmission time.
For \(S=2400\) bytes and \(T_{\mathrm{on}}=2.277\) s, Eq. (6) gives \(B^{*}=8(2400)/(2.277-1.294)=19.53\) kbit/s, approximately 42.2 times the modem's maximum throughput of 463 bit/s. Therefore, the considered acoustic link cannot make the offboard pipeline faster than onboard processing.


\begin{table*}[t]
\centering
\caption{Primary system-level comparison of the selected onboard and offboard pipelines.}
\label{tab:primary_comparison}
\small
\resizebox{\textwidth}{!}{%
\begin{tabular}{llrrrrrrrr}
\toprule
\textbf{Strategy} & \textbf{Selected model} & \textbf{Model size} & \textbf{mAP50} & \textbf{mAP50--95} & \textbf{Local inference} & \textbf{Encode/decode} & \textbf{Payload/frame} & \textbf{Transmission} & \textbf{End-to-end} \\
\midrule
Onboard & Small-Normal & 18.73 MB & 0.8058 & 0.6021 & $2277.35 \pm 361.60$ ms & N/A & Metadata only & N/A & $2.277$ s \\
Offboard & Large-Mixed & 50.02 MB & 0.6007 & 0.4070 & $752.47 \pm 109.80$ ms & $367.73/174.17$ ms &2400 B (38 packets) & $\geq41.469^*$ s & $\geq42.763^*$ s \\
\bottomrule
\multicolumn{10}{p{1.5\textwidth}}{\footnotesize $^*$ Estimated minimum time assuming ideal acoustic channel conditions without packet loss or retransmissions. The observed transmission delay is primarily constrained by the specific acoustic modem selected for this study. Utilizing state-of-the-art modems, which currently achieve throughputs in the kilobits per second (kbps) range, could reduce this latency below 10 seconds.} \\
\end{tabular}%
}
\end{table*}

\subsection{Class-Wise and Qualitative Results}

Table~\ref{tab:classwise_selected_deployments} reports the class-wise performance of the two selected deployment candidates under their operating conditions. At the class level, both deployment candidates show stronger performance on visually distinctive or more frequent categories such as diver, jellyfish, and Unknown. The onboard candidate  generally outperforms the offboard candidate. The onboard candidate achieves high mAP50--95 for jellyfish, diver, Unknown, and turtle on original images, while the offboard candidate retains comparatively strong performance on encoded--decoded images for jellyfish, diver, corals, Unknown, and turtle. The largest remaining weaknesses for the offboard candidate are fish and starfish, which achieve lower mAP50--95 values under encoded--decoded evaluation. These classes are likely more affected by small object size, low contrast, background clutter, and loss of fine visual details after encoding and decoding.

\begin{table}[t]
\centering
\caption{Class-wise performance for the selected deployment candidates under their corresponding operating conditions.}
\label{tab:classwise_selected_deployments}
\resizebox{\columnwidth}{!}{%
\begin{tabular}{lcccccc}
\toprule
& \multicolumn{3}{c}{\textbf{Onboard model}} & \multicolumn{3}{c}{\textbf{Offboard model}} \\
\cmidrule(lr){2-4}\cmidrule(lr){5-7}
\textbf{Class} & \textbf{P} & \textbf{R} & \textbf{mAP50--95} & \textbf{P} & \textbf{R} & \textbf{mAP50--95} \\
\midrule
Unknown   & 0.8483 & 0.7553 & 0.6783 & 0.7912 & 0.6549 & 0.4649 \\
Scallop   & 0.7913 & 0.6504 & 0.5132 & 0.6592 & 0.5584 & 0.4279 \\
Starfish  & 0.8158 & 0.6519 & 0.5614 & 0.7321 & 0.2617 & 0.1382 \\
Fish      & 0.8166 & 0.6454 & 0.4546 & 0.6410 & 0.3562 & 0.2102 \\
Corals    & 0.8313 & 0.7592 & 0.5129 & 0.8365 & 0.7081 & 0.4805 \\
Diver     & 0.8250 & 0.8082 & 0.7011 & 0.8218 & 0.6616 & 0.5367 \\
Turtle    & 0.8421 & 0.9296 & 0.6715 & 0.8172 & 0.4507 & 0.4522 \\
Jellyfish & 0.9200 & 0.5746 & 0.7235 & 0.7642 & 0.6565 & 0.5452 \\
\midrule
\textbf{Overall} & \textbf{0.8363} & \textbf{0.7218} & \textbf{0.6021} & \textbf{0.7579} & \textbf{0.5385} & \textbf{0.4070} \\
\bottomrule
\end{tabular}%
}
\end{table}

\section{Discussion}
\label{sec:discussion}

\subsection{When Onboard Inference Is Preferable}
Onboard inference is preferable when the robot must maintain perception during communication loss, when control decisions require bounded local latency like in teleoperation tasks \cite{iacoponi2023wireless}, or when transmitting visual data is too expensive. It also reduces central infrastructure dependence and limits exposure of raw imagery. Its suitability depends on whether the embedded model provides adequate accuracy and whether its measured latency satisfies the robot's control or monitoring rate.

\subsection{When Offboard Inference Is Preferable}
Offboard inference is preferable when the larger detector provides a meaningful accuracy gain and the communication link can deliver encoded frames with acceptable delay and reliability. Centralized inference also simplifies model updates and may support more computationally demanding processing. However, reporting GPU inference latency alone would overstate its benefit; encoding and transmission must be included in the end-to-end result.
The Arduino UNO Q results demonstrate the computational cost of performing object detection entirely onboard. The detector required approximately 2.28 s per image on average, limiting the processing rate to 0.439 FPS. This throughput is unlikely to support high-frame-rate visual servoing or rapid obstacle avoidance. However, onboard inference remains independent of communication availability and provides a predictable upper-bound latency without transmission delays. It may therefore remain suitable for low-speed monitoring, periodic inspection, or missions in which communication with an external computing unit is intermittent or unavailable.

The observed variation also highlights the importance of reporting latency distributions rather than a single average value. Although the minimum measured latency was approximately 1.48 s, 5\% of the evaluated samples required more than approximately 2.79 s, and the slowest inference required 3.11 s. For time-sensitive robotic tasks, the upper-percentile latency may be more operationally relevant than the mean.


\subsection{Limitations}
The study is limited by the use of one underwater dataset and one embedded platform. 
Packet loss, retransmission, protocol overhead, and variable throughput may not be fully represented by an offline encoder--decoder simulation. 
The evaluation is frame-based and does not assess tracking stability or closed-loop control. Finally, only full onboard and full offboard inference are evaluated; selective transmission and adaptive hybrid execution remain future work.

\section{Conclusions}

This paper compares onboard and offboard deployment strategies for underwater object detection on a small robotic platform, using cross-domain experiments to select the best candidate for each pipeline. The results show that, under our acoustic-link conditions, onboard inference provides both higher detection accuracy and substantially lower end-to-end latency: offboard detector processing is faster in isolation, but transmission time dominates the pipeline. For bio-inspired robots relying on small, low-throughput acoustic modems, onboard detection is therefore the more efficient choice, aided by recent edge-hardware acceleration.

These results are specific to the modem used here, chosen for its compact, easy-to-integrate form factor; higher-throughput (and typically bulkier) modems would narrow this gap and could make offboard inference competitive. The comparative methodology itself, however, generalizes to other robotic systems and communication hardware. More broadly, this work offers a practical framework for allocating underwater perception tasks between onboard and offboard execution under varying accuracy, latency, and communication constraints. Beyond detection, the autoencoder-based compression approach may also enable full-image or video transmission over acoustic channels for tasks such as teleoperation.





 \section*{ACKNOWLEDGMENT}
 This work was supported by the projects ``Online vs Offline Detection in the Marine Environment", and ``Physics-Informed LLMs for Assessing Environmental Stressors'',  in Abu Dhabi’s Marine Ecosystems", funded by  SAFIR, Sorbonne University Abu Dhabi.


\bibliographystyle{IEEEtran}
\bibliography{sample}

@misc{succorfishDelphis,
  author       = {{Succorfish Ltd.}},
  title        = {{Delphis Underwater Acoustic Modem}},
  howpublished = {\url{https://succorfish.com/our-products/underwater-acoustic-modem/}}
  }

@inproceedings{iacoponi2023wireless,
  title={Wireless teleoperation of {HSURF} artificial fish in complex paths},
  author={Iacoponi, Saverio and Mankovskii, Nikita and El Hanbaly, Mohammed and Infanti, Andrea and Alhajeri, Shamma and Renda, Federico and Stefanini, Cesare and De Masi, Giulia},
  booktitle={OCEANS 2023-Limerick},
  pages={1--5},
  year={2023},
  organization={IEEE}
}

@inproceedings{luvisutto2022robotic,
  title={Robotic swarm for marine and submarine missions: Challenges and perspectives},
  author={Luvisutto, Alberto and Al Shehhi, Aaesha and Mankovskii, Nikita and Renda, Federico and Stefanini, Cesare and De Masi, Giulia},
  booktitle={2022 IEEE/OES autonomous underwater vehicles symposium (AUV)},
  pages={1--8},
  year={2022},
  organization={IEEE}
}

@article{infanti2026,
author = {Infanti, Andrea and Iacoponi, Saverio and Alameri, Saif and El Hanbaly, Mohamed and Tarnini, Mohammed and Stefanini, Cesare and Masi, Giulia De and Renda, Federico},
title = {Formation Control With Obstacle Avoidance of Underwater Swarms Based on Relative Visual Feedback},
journal = {Journal of Field Robotics},
volume = {n/a},
number = {n/a},
pages = {},
doi = {https://doi.org/10.1002/rob.70299},
url = {https://onlinelibrary.wiley.com/doi/abs/10.1002/rob.70299},
eprint = {https://onlinelibrary.wiley.com/doi/pdf/10.1002/rob.70299}
}

@article{petillot2019underwater,
  author  = {Petillot, Yvan and Antonelli, Gianluca and Casalino, Giuseppe and Ferreira, Fausto},
  title   = {Underwater Robots: From Remotely Operated Vehicles to Intervention-Autonomous Underwater Vehicles},
  journal = {IEEE Robotics \& Automation Magazine},
  volume  = {26},
  number  = {2},
  pages   = {94--101},
  year    = {2019},
  doi     = {10.1109/MRA.2019.2908063}
}

@inproceedings{akkaynak2018revised,
  author    = {Akkaynak, Derya and Treibitz, Tali},
  title     = {A Revised Underwater Image Formation Model},
  booktitle = {Proceedings of the IEEE Conference on Computer Vision and Pattern Recognition (CVPR)},
  pages     = {6723--6732},
  year      = {2018},
  doi       = {10.1109/CVPR.2018.00703}
}

@inproceedings{akkaynak2019seathru,
  author    = {Akkaynak, Derya and Treibitz, Tali},
  title     = {Sea-Thru: A Method for Removing Water from Underwater Images},
  booktitle = {Proceedings of the IEEE/CVF Conference on Computer Vision and Pattern Recognition (CVPR)},
  pages     = {1682--1691},
  year      = {2019},
  doi       = {10.1109/CVPR.2019.00178}
}

@inproceedings{kang2017neurosurgeon,
  author    = {Kang, Yiping and Hauswald, Johann and Gao, Cao and Rovinski, Austin and Mudge, Trevor and Mars, Jason and Tang, Lingjia},
  title     = {Neurosurgeon: Collaborative Intelligence Between the Cloud and Mobile Edge},
  booktitle = {Proceedings of the Twenty-Second International Conference on Architectural Support for Programming Languages and Operating Systems},
  pages     = {615--629},
  year      = {2017},
  publisher = {ACM},
  doi       = {10.1145/3037697.3037698}
}

@article{akyildiz2005underwater,
  author  = {Akyildiz, Ian F. and Pompili, Dario and Melodia, Tommaso},
  title   = {Underwater Acoustic Sensor Networks: Research Challenges},
  journal = {Ad Hoc Networks},
  volume  = {3},
  number  = {3},
  pages   = {257--279},
  year    = {2005},
  doi     = {10.1016/j.adhoc.2005.01.004}
}

@article{kaushal2016underwater,
  author  = {Kaushal, Hemani and Kaddoum, Georges},
  title   = {Underwater Optical Wireless Communication},
  journal = {IEEE Access},
  volume  = {4},
  pages   = {1518--1547},
  year    = {2016},
  doi     = {10.1109/ACCESS.2016.2552538}
}

@inproceedings{uplavikar2019underwater,
  author    = {Uplavikar, Pritish M. and Wu, Zhenyu and Wang, Zhangyang},
  title     = {All-in-One Underwater Image Enhancement Using Domain-Adversarial Learning},
  booktitle = {Proceedings of the IEEE/CVF Conference on Computer Vision and Pattern Recognition Workshops},
  year      = {2019}
}

@article{zhao2022yolouod,
  author  = {Zhao, Shijia and Zheng, Jiachun and Sun, Shidan and Zhang, Lei},
  title   = {An Improved YOLO Algorithm for Fast and Accurate Underwater Object Detection},
  journal = {Symmetry},
  volume  = {14},
  number  = {8},
  pages   = {1669},
  year    = {2022},
  doi     = {10.3390/sym14081669}
}

@article{mcconnell2022perception,
  author  = {John McConnell and Ivana Collado-Gonzalez and Brendan Englot},
  title   = {Perception for Underwater Robots},
  journal = {Current Robotics Reports},
  volume  = {3},
  issue = {4},
  pages   = {177--186},
  year    = {2022},
  doi     = {10.1007/s43154-022-00096-3}
}

@article{chinchali2021offloading,
  author  = {Sandeep Chinchali and Apoorva Sharma and James Harrison
             and Amine Elhafsi and Daniel Kang and Evgenya Pergament
             and Eyal Cidon and Sachin Katti and Marco Pavone},
  title   = {Network Offloading Policies for Cloud Robotics:
             A Learning-Based Approach},
  journal = {Autonomous Robots},
  volume  = {45},
  pages   = {997--1012},
  year    = {2021},
  doi     = {10.1007/s10514-021-09987-4}
}

@article{kehoe2015cloud,
  author  = {Ben Kehoe and Sachin Patil and Pieter Abbeel and Ken Goldberg},
  title   = {A Survey of Research on Cloud Robotics and Automation},
  journal = {IEEE Transactions on Automation Science and Engineering},
  volume  = {12},
  number  = {2},
  pages   = {398--409},
  year    = {2015},
  doi     = {10.1109/TASE.2014.2376492}
}

@article{mohanarajah2015rapyuta,
  author  = {Gajamohan Mohanarajah and Dominique Hunziker and Raffaello D'Andrea
             and Markus Waibel},
  title   = {Rapyuta: A Cloud Robotics Platform},
  journal = {IEEE Transactions on Automation Science and Engineering},
  volume  = {12},
  number  = {2},
  pages   = {481--493},
  year    = {2015},
  doi     = {10.1109/TASE.2014.232955Cloud}
}

@inproceedings{dayoub2015starfish,
  author    = {Feras Dayoub and Matthew Dunbabin and Peter Corke},
  title     = {Robotic Detection and Tracking of Crown-of-Thorns Starfish},
  booktitle = {Proceedings of the IEEE/RSJ International Conference on
               Intelligent Robots and Systems (IROS)},
  pages     = {1921--1928},
  year      = {2015}
}

@inproceedings{shkurti2017convoying,
  author    = {Florian Shkurti and Wei-Di Chang and Peter Henderson
               and Md Jahidul Islam and Juan Camilo Gamboa Higuera
               and others},
  title     = {Underwater Multi-Robot Convoying Using Visual Tracking
               by Detection},
  booktitle = {Proceedings of the IEEE/RSJ International Conference on
               Intelligent Robots and Systems (IROS)},
  pages     = {4189--4196},
  year      = {2017}
}

@article{li2018watergan,
  author  = {Jie Li and Katherine A. Skinner and Ryan M. Eustice
             and Matthew Johnson-Roberson},
  title   = {{WaterGAN}: Unsupervised Generative Network to Enable
             Real-Time Color Correction of Monocular Underwater Images},
  journal = {IEEE Robotics and Automation Letters},
  volume  = {3},
  number  = {1},
  pages   = {387--394},
  year    = {2018}
}

@article{islam2020fast,
  author  = {Md Jahidul Islam and Youya Xia and Junaed Sattar},
  title   = {Fast Underwater Image Enhancement for Improved Visual Perception},
  journal = {IEEE Robotics and Automation Letters},
  volume  = {5},
  number  = {2},
  pages   = {3227--3234},
  year    = {2020}
}
\end{document}